\documentclass[conference]{IEEEtran}
\IEEEoverridecommandlockouts
\usepackage{cite}
\usepackage{amsmath,amssymb,amsfonts}
\usepackage{graphicx}
\usepackage{textcomp}
\usepackage{xcolor}
\usepackage{booktabs}
\usepackage{multirow}
\usepackage{array}
\usepackage{tikz}
\usetikzlibrary{positioning,arrows.meta,fit,calc,backgrounds,decorations.pathreplacing}
\usepackage[hidelinks]{hyperref}
\hypersetup{pdfauthor={},pdfsubject={}}

\makeatletter\def\@IEEEtablecaptionsepspace{\vskip 3pt\relax}\makeatother   % tables: caption above, keep a real gap

\newcommand{\myla}{Myla}
\newcommand{\x}{$\times$}

\begin{document}

\title{Myla: Maximizing Yield on Lean Hardware for Resource-Constrained MoE Inference}

\author{\IEEEauthorblockN{Sanjali Yadav, Helya Hosseini, Ubaid Bakhtiar, Donghyeon Joo, Rishit Ghosh and Bahar Asgari
}
\IEEEauthorblockA{University of Maryland, College Park}}

\maketitle

\begin{abstract}
Older GPUs remain in workstations and compute clusters, yet modern inference software increasingly targets newer hardware, leaving these devices with limited support or poor performance on emerging workloads. We present \myla{}, a runtime that repurposes resource-constrained CPU--GPU systems for local Mixture-of-Experts (MoE) inference. Rather than treating the CPU as a passive offload device, \myla{} makes it a first-class compute engine, adapting to each platform's GPU memory, CPU throughput, arithmetic support, and PCIe bandwidth. Hardware measurements guide expert-granular GPU residency and phase-specific execution. Reuse-aware prefill decides when to execute experts on the CPU or stream their weights to the GPU, while decode keeps weights stationary to avoid repeated expert-weight transfers. Fused CPU kernels, generation-compatible GPU kernels, and lightweight layer-granular coordination overlap CPU and GPU work. An analytical model predicts unseen-model decode throughput with 4.8\% mean error to guide deployment decisions. Across seven lean systems, \myla{} achieves a 1.35\x{} geometric-mean speedup over tuned llama.cpp. With \myla{} on both platforms, lean GPUs deliver up to 3.2\x{} the generated tokens/s per GPU acquisition dollar of a consumer-grade RTX~3090.
\end{abstract}

\section{Introduction}
The rapid growth of artificial intelligence has intensified demand for computational hardware as increasingly capable models require more memory and compute. Scaling accelerators involves more than arithmetic throughput. High-bandwidth memory integration faces packaging constraints~\cite{ou2025opticalhbm}, while the high cost of large language model (LLM) inference hardware limits broader access~\cite{zhang2024llmcompass,song2024powerinfer}. These challenges motivate making better use of existing compute resources for individuals, researchers, and smaller organizations.

This makes an often-overlooked resource important: \emph{the compute we already possess}. These resources face both \emph{software-support} and \emph{performance} gaps. Popular inference stacks exclude many older GPUs. vLLM requires compute capability~7.5 or higher~\cite{vllmGpuRequirements}, while TensorRT-LLM~\cite{tensorrtllmSupportMatrix} and KTransformers' \texttt{kt-kernel}~\cite{10.1145/3731569.3764843,ktransformersKtKernelSupport} target Ampere or newer. Meanwhile, llama.cpp~\cite{Gerganov2023llamacpp} and ik\_llama.cpp~\cite{ikawrakow2024ikllama} support older GPUs, but hardware-dependent expert placement, CPU execution, and PCIe transfers limit their MoE performance. \myla{} closes this performance gap, repurposing these systems as practical MoE inference platforms rather than leaving them behind.

\begin{figure}[!htbp]
\centering
\includegraphics[width=\columnwidth]{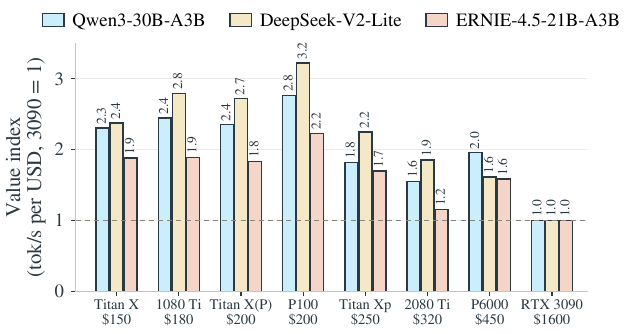}
\caption{Inference value (generated tokens/s per GPU card acquisition dollar), based on November 2026 price estimates for card acquisition only. Relative to the RTX~3090, \myla{} reaches up to 3.2\x{} the reference value.}
\label{fig:value-intro}
\end{figure}

Improving inference on this hardware is particularly valuable for proprietary-data workloads, on-premises deployment, and environments with limited connectivity, which often serve one request at a time. We therefore target batch-one latency. We term CPU--GPU systems constrained by GPU memory, CPU throughput, interconnect bandwidth, or arithmetic support \emph{lean hardware}. Many of these GPUs were originally purchased for gaming, professional visualization, scientific computing, or earlier generations of deep learning training. \myla{} repurposes them for modern MoE inference. As software support and optimization concentrate on newer GPUs, these systems can remain underutilized for MoE inference. Fig.~\ref{fig:value-intro} illustrates the potential to unlock their inference value. With \myla{}, lean hardware delivers up to 3.2\x{} the generated tokens per second per GPU acquisition dollar of a consumer-grade RTX~3090 across the evaluated MoE models.

This opportunity is especially relevant to sparse Mixture-of-Experts (MoE) models~\cite{shazeer2017outrageouslylargeneuralnetworks,fedus2022switchtransformersscalingtrillion,deepseekmoe,qwen3}. They activate only a few experts per token, increasing model capacity without proportional growth in computation. However, the weights of all experts must remain accessible and can collectively exceed GPU memory. Efficient inference therefore depends on which experts reside on the GPU, which execute on the CPU, and when transferring their weights is worthwhile. These tradeoffs differ between prefill, which can reuse experts across prompt tokens, and sequential decode, which offers much less reuse.

Recent MoE inference systems explore caching, prefetching, offloading, heterogeneous scheduling, and sparse acceleration~\cite{xue2025moeinfinityefficientmoeinference,hwang2024pre,tang2024hobbit,moelightening,li2025comoe,yadav2026mira,umeike2026xami,wu2025samoyeds}. Their effectiveness, however, depends on hardware capabilities. Fiddler's CPU execution path~\cite{kamahori2024fiddler} becomes costly on modest hosts. HybriMoE~\cite{zhong2025hybrimoe} incurs substantial prefetch-wait and coordination overhead during decode. KTransformers~\cite{10.1145/3731569.3764843} benefits from AMX-optimized CPU kernels unavailable on older processors. These designs largely assume capabilities that older systems lack (Table~\ref{tab:prior}). \myla{} instead makes lean hardware its design target, using \emph{hardware capability characterization}. Measured execution and transfer costs guide hardware-aware execution and expert orchestration on each system.

We present \myla{}, a runtime for efficient local MoE inference across lean CPU--GPU systems. Our contributions are as follows:
\begin{itemize}
\item \textbf{Repurposing lean hardware for MoE inference.} We identify software-support and performance gaps for older CPU--GPU systems and show that designing for their constraints enables cost-effective MoE inference, reaching up to 3.2\x{} the tokens/s per GPU acquisition dollar of an RTX~3090 (Section~\ref{sec:eval}).
\item \textbf{Hardware-aware execution and expert orchestration.} We match specialized CPU and GPU kernels to each platform's instruction and arithmetic capabilities, combining fused CPU experts with lightweight, graph-captured CPU--GPU coordination. Routing calibration guides expert-granular GPU residency, measured CPU and PCIe costs guide reuse-aware prefill partitioning, and decode keeps weights stationary while overlapping CPU and GPU execution (Section~\ref{sec:design}).
\item \textbf{Analytical deployment modeling.} An offline model built from measured hardware costs and routing statistics predicts decode throughput for unseen models with 4.8\% mean error, guiding expert placement, VRAM allocation, and GPU selection (Section~\ref{sec:model}).
\item \textbf{Evaluation across lean hardware.} Across seven lean systems and an RTX~A4000 comparison, \myla{} achieves a 1.35\x{} geometric-mean speedup over tuned llama.cpp on lean hardware, where the baseline consumes 1.34\x{} as much energy (Section~\ref{sec:eval}).
\end{itemize}

\section{MoE Inference on Lean Hardware}
\label{sec:bg}
\begin{table}[t]
\caption{Hardware and workload assumptions behind existing MoE approaches.}
\label{tab:prior}
\centering
\scriptsize
\setlength{\tabcolsep}{2.5pt}
\renewcommand{\arraystretch}{1.08}
\begin{tabular}{@{}>{\raggedright\arraybackslash}p{0.60\columnwidth}>{\raggedright\arraybackslash}p{0.36\columnwidth}@{}}
\toprule
Existing approach & Relies on \\
\midrule
\textbf{(1)} Caching / prefetching~\cite{xue2025moeinfinityefficientmoeinference,tang2024hobbit,zhong2025hybrimoe,yadav2026mira} & Reuse amortizes copies \\
\textbf{(2)} CPU expert execution~\cite{kamahori2024fiddler,li2025comoe} & Fast CPU experts \\
\textbf{(3)} Hybrid CPU--GPU scheduling~\cite{kamahori2024fiddler,10.1145/3731569.3764843,zhong2025hybrimoe} & Cheap CPU--GPU handoffs \\
\textbf{(4)} Whole-layer placement~\cite{Gerganov2023llamacpp} & Whole layers fit VRAM \\
\textbf{(5)} Pipelined / streamed offloading~\cite{moelightening,sheng2023flexgen,kwon2023efficient} & Batches hide transfers \\
\textbf{(6)} Low-precision / 2:4-sparse kernels~\cite{umeike2026xami,wu2025samoyeds} & Supported matrix units \\
\textbf{(7)} Current software stacks~\cite{kwon2023efficient} & Newer GPU support \\
\bottomrule
\end{tabular}
\vspace{-8pt}
\end{table}

\textbf{Optimization targets across lean hardware.}
Existing runtimes serve experts that exceed GPU memory~\cite{kamahori2024fiddler,zhong2025hybrimoe,10.1145/3731569.3764843,li2025comoe}, and many recent techniques target newer GPUs or specific CPU, GPU-memory, interconnect, and arithmetic capabilities (Table~\ref{tab:prior}). These resources vary across lean hardware, as do the reuse patterns of prefill and decode, so a technique effective on one system or phase may not suit another.

\begin{figure}[!t]
\centering
\includegraphics[width=0.48\columnwidth]{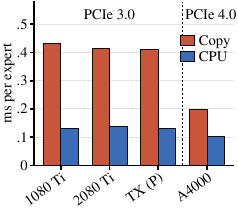}\hfill
\includegraphics[width=0.48\columnwidth]{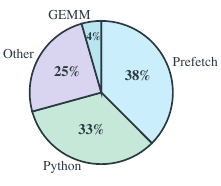}
\caption{PCIe transfer vs.\ CPU execution (left) and HybriMoE decode breakdown on RTX~3090 with DeepSeek-V2-Lite (right).}
\label{fig:lean-measurements}
\end{figure}

\begin{figure*}[!t]
\centering
\includegraphics[width=0.95\textwidth,trim={0.1cm 2.4cm 0.1cm 1.6cm},clip]{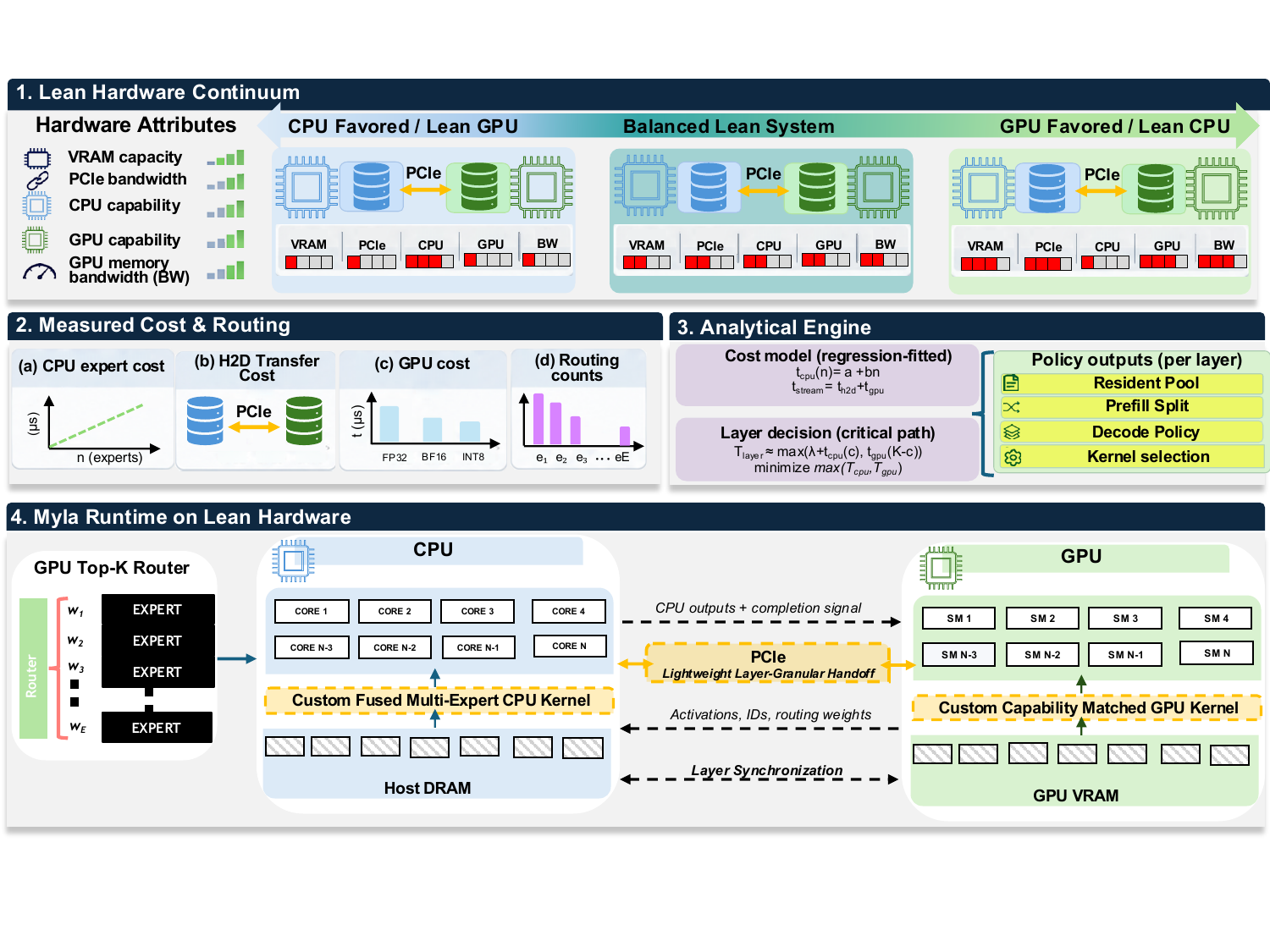}
\vspace{2pt}
\caption{\textbf{\myla{} system overview.} Measured CPU/GPU execution and transfer costs and expert-routing statistics drive an analytical engine for comparing machines, VRAM budgets, and placement policies, and a runtime that combines expert-granular GPU residency, fused CPU execution, and coordinated CPU--GPU computation.}

\label{fig:overview}
\end{figure*}

\textbf{Movement versus computation.}
Caching and prefetching seek to hide expert transfers behind GPU computation (condition~1). Their benefit depends on whether an expert will be reused enough to amortize the transfer. On PCIe~3.0, copying a 4.7\,MB Qwen3 expert takes 0.41--0.43\,ms, while CPU execution for one decode token takes 0.13--0.14\,ms (left panel of Fig.~\ref{fig:lean-measurements}). CPU cost grows as $t_{cpu}(n)=a+bn$ for $n$ token assignments ($a\approx0.085$, $b\approx0.048$\,ms), so a transfer pays off only beyond $n^\ast=(t_{copy}-a)/b\approx7$. PCIe~4.0 copies in 0.20\,ms, but faster CPU execution ($b\approx0.025$\,ms) still places $n^\ast$ near five. This favors streaming during prefill, where many prompt tokens may share an expert, but often favors CPU execution during decode. Accordingly, copy-on-miss produces 1.72\x{} longer requests than \myla{} on average (up to 2.40\x{}). A faster link can reverse this choice. On an RTX~A4000, copying Qwen3's small experts on a miss is 1.22\x{} faster than CPU execution. Yet placing all routed experts on the CPU is also 1.85\x{} slower than \myla{} (condition~2). Thus, even within lean hardware, the preferred choice shifts with CPU throughput and interconnect speed.

\textbf{Residency and workload parallelism.}
GPU memory and compute shift the balance in the other direction. More available VRAM lets the GPU serve more routed experts without transfers, but whole-layer placement cannot selectively retain frequently used experts across layers (condition~4). At equal VRAM, it incurs 1.19\x{} longer requests than expert-granular placement. On a GTX~1080~Ti running Qwen3, the GPU serves 27\% of expert routes instead of 61\%. With more GPU compute and longer prompts, prefill can likewise benefit from processing more nonresident experts on the GPU. By contrast, pipelined offloading is most effective when concurrent requests or batches hide movement (condition~5). In local batch-one inference, vLLM weight offloading takes 17--28\x{} longer requests on an RTX~2080~Ti.

\textbf{Arithmetic and coordination.}
Arithmetic support and coordination overhead vary across our fleet (conditions~3, 6, and~7). Maxwell and Tesla~P100 lack INT8 \texttt{dp4a} (Table~\ref{tab:hw}). Newer int4/FP8 and 2:4-sparse kernels~\cite{umeike2026xami,wu2025samoyeds} rely on capabilities unavailable on older GPUs. In our tests, vLLM's PyTorch path also lacks required Maxwell/Pascal kernels. Coordination poses a separate bottleneck. On RTX~3090 with DeepSeek-V2-Lite, HybriMoE~\cite{zhong2025hybrimoe} spends 38\% of decode time waiting on prefetch events and 33\% on Python-side selection and launches, but only 4\% on expert GEMMs (Fig.~\ref{fig:lean-measurements}, right). This profile exposes runtime overhead beyond expert arithmetic.

\section{\myla{} Design}
\label{sec:design}

Fig.~\ref{fig:overview} presents \myla{} in four stages: (1) the \emph{lean-hardware continuum} of CPU, GPU, memory, and interconnect capabilities; (2) \emph{measured costs and routing} to characterize each system; (3) an \emph{analytical engine} to evaluate deployment choices; and (4) the \emph{\myla{} runtime}, which combines hardware-aware heterogeneous execution and expert orchestration. \myla{} uses measured capabilities to choose execution and placement policies rather than relying on a fixed CPU--GPU partition.

\subsection{Measured Costs and Routing}
\label{sec:characterization}
\myla{} measures CPU expert execution, GPU compute, and expert-sized PCIe transfers using model-matched microbenchmarks. Fourteen ShareGPT calibration prompts of up to 1K tokens, disjoint from the evaluation prompts, estimate per-layer routing frequencies. It ranks experts across layers to build a stationary, expert-granular GPU pool within the VRAM budget. As in the popularity-based placement of PowerInfer and Fiddler~\cite{song2024powerinfer,kamahori2024fiddler}, and unlike whole-layer placement (condition~4 in Table~\ref{tab:prior}), this retains hot experts without their colder neighbors. The key distinction is how \myla{} uses this residency. Measured costs guide phase-specific CPU--GPU execution, while a single fused, layer-granular CPU region overlaps resident GPU work on generations back to Maxwell. In contrast, Fiddler uses separate CPU operators, and KTransformers' optimized paths target AMX-class CPUs and SM~8.0+ GPUs. The same costs and routing statistics drive deployment predictions. Excluding weight loading, characterization and pool construction take 49 to 95\,s on all eight systems (DeepSeek-V2-Lite) and at most 98\,s across four models.

\subsection{Analytical Engine for Deployment Decisions}
\label{sec:model}
Rather than benchmarking every \emph{system, VRAM budget, and placement policy} for a new model, \myla{}'s analytical engine predicts decode throughput for each candidate from hardware characterization and routing statistics.

For a candidate placement $P$, let $\pi_l(P)$ denote the fraction of expert routes served by resident GPU experts in layer $l$. With $K$ selected experts per token, the CPU route count is approximated by $c\sim\mathrm{Bin}(K,1-\pi_l)$. The predicted token time is
\begin{equation}
T_{tok}=T_0+\sum_l\left[t_A+
\mathbb{E}_c\!\left[\max\!\left(\lambda+t_{cpu}(c),\,t_{gpu}(K-c)\right)\right]\right],
\label{eq:model}
\end{equation}
where $T_0$ captures non-MoE work, $t_A$ attention and routing, and $\lambda$ coordination overhead. CPU execution follows $t_{cpu}(c)=a+bc$ for $c>0$ (zero otherwise), as in Section~\ref{sec:bg}, and GPU execution $t_{gpu}(h)=s_0+s_1h$, including shared experts. The maximum captures overlapping CPU--GPU execution and identifies the layer's critical path.

Each machine is characterized once, by fitting its parameters to decode with empty and full expert pools for two reference models. Synthetic CPU measurements and calibration routing then describe any target model without timing it. Characterization from Qwen3 and DeepSeek-V2-Lite thus supports predictions for unseen model families. By comparing candidate machines, VRAM budgets, and expert-placement policies, the engine supports deployment planning as models and available hardware change (Section~\ref{sec:eval-model}).

\subsection{\myla{} Runtime on Lean Hardware}
\label{sec:runtime}
\textbf{CPU as a first-class engine.}
Moving nonresident experts can cost more than computing them on the CPU (condition~1), while CPU-only execution idles the GPU (condition~2). \myla{} bridges these choices by running resident experts and non-expert operations on the GPU while the CPU serves nonresident experts concurrently. CPU computation thus complements GPU residency.

\textbf{Fused CPU expert execution.}
To make CPU work practical for small expert operations, \myla{} quantizes activations once per layer and executes all CPU-routed experts in a single parallel region. Threads share work across expert up/gate projections, fuse the gated activation, and accumulate the down-projection outputs with routing weights directly into host-mapped memory. This avoids the intermediate tensors, synchronization points, and repeated dispatch of operator-by-operator execution. CPU dot-product kernels use the host's supported vector instructions.

\textbf{GPU execution across generations.}
Modern low-precision kernels frequently exploit specialized matrix units unavailable on earlier GPUs (condition~6 in Table~\ref{tab:prior}). \myla{} instead uses quantized resident-expert GEMV and graph-captured execution during decode. For prefill, it groups routed tokens by expert and uses INT8 \texttt{dp4a} on SM~6.1+ GPUs and FP32 FMA on INT8 weights otherwise (Table~\ref{tab:hw}). This maintains efficient expert execution across GPU generations. The grouped prefill kernel achieves 2.3--5.7\x{} higher throughput than a dequantize-plus-cuBLAS fallback in microbenchmarks.

\textbf{Overlapped execution and lightweight control.}
On lean hardware, small expert operations make per-expert dispatch and synchronization costly relative to computation (condition~3). \myla{} instead uses one layer-granular handoff. The GPU router exposes activations, expert IDs, and routing weights in host-mapped pinned memory, then raises a mapped flag on which the CPU spin-waits. The host launches the next graph segment after the CPU writes its outputs, preserving layer dependencies without in-graph synchronization. Spinning power is included in measured energy. A single fused CPU region executes nonresident experts while the captured GPU graph processes resident and shared experts. The next graph segment reads CPU outputs from mapped memory and combines results without per-expert copies. This preserves overlap despite small work units. On GTX~1080~Ti, 242\,$\mu$s of GPU expert work overlaps 384\,$\mu$s of CPU work.

\textbf{Reuse-aware prefill.}
Rather than fixing a single execution path for nonresident experts, \myla{} uses prompt-token reuse to choose CPU execution or GPU streaming per layer (conditions~1,5). Setup-time profiling measures transfer time $t_{copy}$ and CPU cost $t_{cpu}(n)=a+bn$ for $n$ assignments. Each layer orders experts by assignment count and chooses the CPU/streaming split minimizing $\max(T_{cpu},T_{pcie})$, with $T_{pcie}$ accounting for selected weight transfers. Pipelined buffers overlap streaming, GPU, and CPU work.

\textbf{Weight-stationary decode.}
Single-token decode offers little opportunity to amortize transfers, so \myla{} keeps resident experts on the GPU and executes nonresident experts on the CPU, overlapping both processors within each layer. When the model fits in VRAM, execution uses a GPU-only captured graph. Prefill and decode therefore share the resident expert pool but follow different weight-movement policies.

% Declare the wide evaluation figure before the Evaluation section so IEEEtran
% can place it at the top of the following page instead of deferring it.
\begin{figure*}[!t]
\centering
\includegraphics[width=\textwidth]{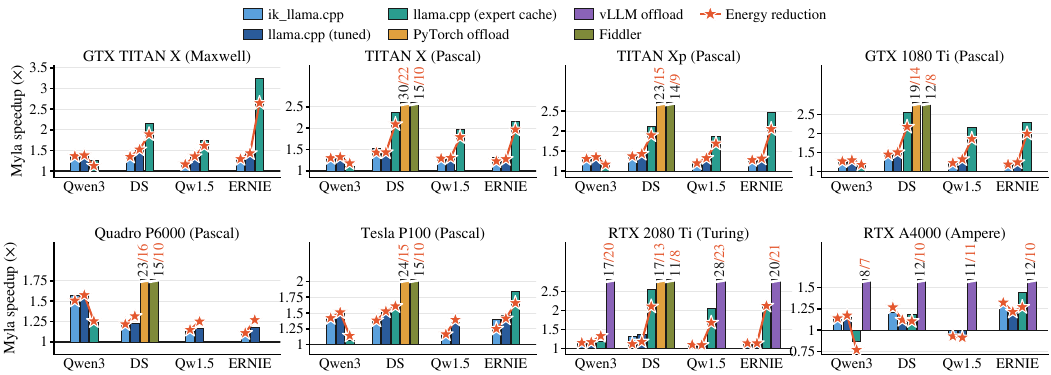}
\caption{End-to-end \myla{} speedup over supported baselines across GPU--model pairs, short and long ShareGPT prompts combined (baseline time or energy divided by \myla{}). Bars show latency and markers show energy. Values beyond the plotted range are annotated. Missing results indicate unsupported or inapplicable configurations. Default and whole-layer llama.cpp appear in the text only.}
\label{fig:h2h}
\end{figure*}

\section{Evaluation}
\label{sec:eval}
We evaluate \myla{}'s performance and energy, the contribution of its execution and orchestration mechanisms, and the analytical engine's predictions for unseen models.

\begin{table}[t]
\caption{Evaluated systems and MoE models (peak GPU memory BW in GB/s and prefill arithmetic for experts/dense layers).}
\label{tab:hw}
\vspace{-7pt}
\centering
\scriptsize
\renewcommand{\arraystretch}{0.96}
\setlength{\tabcolsep}{1.7pt}
\begin{tabular}{@{}llrrll@{}}
\toprule
GPU & Arch. & VRAM & BW & Arith. & Host CPU (ISA) \\
\midrule
GTX TITAN X & Maxwell & 12 & 336 & FP32/32 & Xeon E5-2630 (AVX2) \\
TITAN X (P) & Pascal & 12 & 480 & dp4a/32 & Xeon E5-2683 (AVX2) \\
TITAN Xp & Pascal & 12 & 548 & dp4a/32 & Xeon Gold 6146 (AVX-512) \\
GTX 1080 Ti & Pascal & 11 & 484 & dp4a/32 & Xeon E5-2683 (AVX2) \\
Quadro P6000 & Pascal & 24 & 432 & dp4a/32 & Xeon E5-2683 (AVX2) \\
Tesla P100 & Pascal & 16 & 732 & FP32/16 & Xeon E5-2683 (AVX2) \\
RTX 2080 Ti & Turing & 11 & 616 & dp4a/16 & Xeon Silver 4216 (VNNI) \\
RTX A4000 & Ampere & 16 & 448 & dp4a/BF16 & EPYC 7302 (AVX2) \\
\midrule
\multicolumn{6}{@{}l}{\textbf{Models} (routed experts / active per token + shared)} \\
\multicolumn{6}{@{}l}{Qwen3-30B-A3B~\cite{qwen3} (128/8), DeepSeek-V2-Lite~\cite{deepseekv2} (64/6+2),} \\
\multicolumn{6}{@{}l}{Qwen1.5-MoE~\cite{qwen15moe} (60/4+1), ERNIE-4.5-21B~\cite{ernie45} (64/6+2),} \\
\multicolumn{6}{@{}l}{OLMoE-1B-7B~\cite{olmoe} (64/8)} \\
\bottomrule

\end{tabular}
\vspace{-5pt}
\end{table}

\subsection{Experimental Setup}
\label{sec:eval-setup}
\textbf{Systems and models.}
Table~\ref{tab:hw} lists seven lean CPU--GPU systems (Maxwell--Turing) and the newer RTX~A4000 (Ampere), each using eight pinned CPU cores. The systems differ in VRAM capacity, host instruction sets, and CPU--GPU communication costs, exposing different bottlenecks for the same inference workload. We evaluate four MoE families with varying expert counts (Table~\ref{tab:hw}). OLMoE is held out for analytical-model validation on the seven lean GPUs, but used for calibration on RTX~A4000. Our primary comparisons use 8-bit weights, with at most 0.2\% difference in WikiText-2 perplexity between \myla{} and llama.cpp. KV caches, activations, and runtime buffers further reduce the VRAM available for resident experts. 

\textbf{Workloads.}
Following Fiddler's ShareGPT-based evaluation~\cite{kamahori2024fiddler}, we select 32 held-out ShareGPT prompts~\cite{sharegpt} comprising 16 short (120--300 tokens) and 16 long (850--1150 tokens), each generating 256 greedy tokens without early stopping or prompt caching. We run these on every supported GPU--model pair. To stress prefill, we use eight LongBench NarrativeQA stories~\cite{bai2024longbench} at 8K, 16K, and 32K context lengths with 256 output tokens. To stress decode, we use four held-out $\sim$1K-token ShareGPT prompts generating 2,048 or 8,192 tokens. Both extended workloads run on GTX~1080~Ti, RTX~2080~Ti, and RTX~A4000 across four models.

\textbf{Baselines and measurement.}
Baselines include llama.cpp~\cite{Gerganov2023llamacpp} (tuned, default, cached, and whole-layer), ik\_llama.cpp~\cite{ikawrakow2024ikllama}, vLLM~\cite{kwon2023efficient} (RTX~2080~Ti, A4000), and, for DeepSeek-V2-Lite, PyTorch offloading~\cite{paszke2019pytorch} and Fiddler~\cite{kamahori2024fiddler}. KTransformers~\cite{10.1145/3731569.3764843} (SGLang/\texttt{kt-kernel}) and HybriMoE~\cite{zhong2025hybrimoe} (Marlin) require SM~8.0+ GPU kernels~\cite{ktransformersKtKernelSupport,hybrimoeMarlinSupport}, so RTX~A4000 is the only supported GPU among the evaluated systems. Fig.~\ref{fig:lean-measurements} (right) profiles HybriMoE separately on an RTX~3090 with a dual EPYC~7302 host, the system used for the value comparison. All runtimes receive matching token IDs. llama.cpp tuning sweeps \texttt{-ngl}/\texttt{-ncmoe} placement, \texttt{-ot} partial-layer expert overrides, and batch/microbatch sizes per GPU--model pair, reporting the fastest fitting setting and faster of two runs. We measure full-request latency, including prefill and decode, and energy using CPU RAPL~\cite{linuxRAPL} and GPU NVML~\cite{nvidiaNVML}.

\subsection{End-to-End Performance and Value}
\label{sec:eval-main}
\begin{figure*}[t]
\centering
\includegraphics{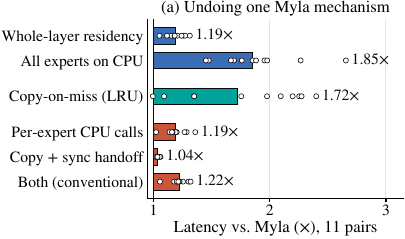}\hfill
\includegraphics{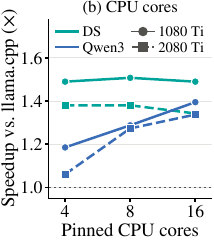}\hfill
\includegraphics{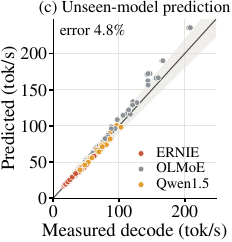}\hfill
\includegraphics{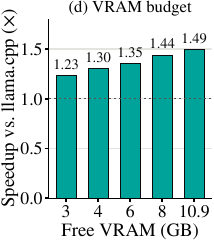}
\vspace{5pt}
\caption{\textbf{Mechanisms and sensitivity.} (a) Request latency when one \myla{} mechanism is undone (blue for expert-granular placement, teal for weight-stationary decode, and red for fused CPU execution). Bars represent the geometric mean, and dots represent 11 GPU--model pairs. (b) Speedup over tuned llama.cpp with 4, 8, and 16 pinned cores (llama.cpp threads matched). (c) Predicted versus measured decode tokens/s for held-out models ($\pm$10\% band). (d) Speedup over llama.cpp across GTX~1080~Ti free-VRAM budgets (DeepSeek-V2-Lite).}
\label{fig:decomp}
\end{figure*}

\textbf{Latency and energy.}
On seven lean CPU--GPU systems (Fig.~\ref{fig:h2h}), \myla{} achieves geometric-mean speedups of 1.35\x{}, 1.31\x{}, and 1.39\x{} over tuned llama.cpp, ik\_llama.cpp, and default llama.cpp, with corresponding energy gains of 1.34\x{}, 1.26\x{}, and 1.37\x{}. Compared with expert caching and Ollama-style whole-layer placement, latency improves by 1.81\x{} and 1.90\x{}, with 1.67\x{} and 1.71\x{} energy gains, respectively. Across all 28 lean GPU--model pairs, \myla{} sustains 24--105 decode tokens/s, versus 17--78 for tuned llama.cpp. The benefit comes from retaining individual experts on the GPU and executing the remainder on the CPU without decode-time expert-weight transfers. Where the model fits in VRAM (four P6000/P100 pairs), \myla{}'s GPU execution alone yields 1.23\x{}, while offloaded pairs gain 1.38\x{}. The advantage holds at 4-bit. With llama.cpp's Q4\_0 experts (bit-identical weights), \myla{} is 1.26--1.37\x{} faster and 1.27--1.36\x{} more energy efficient on GTX~1080~Ti with Qwen3 at matched perplexity. Among the seven lean systems, vLLM is compatible only with the RTX~2080~Ti, where \myla{} is 17--28\x{} faster. Against PyTorch offloading, \myla{} is 17--30\x{} faster. Both baselines repeatedly transfer nonresident experts over PCIe. Fiddler also executes nonresident experts on the CPU, but as separate operators. \myla{}'s fused INT8 CPU experts and layer-granular coordination make it 11--15\x{} faster. With INT8 Fiddler experts, \myla{} remains 10.6--12.8\x{} faster.

\textbf{RTX~A4000 comparison.}
We include the newer Ampere RTX~A4000, outside the seven lean Maxwell--Turing systems, to evaluate additional supported baselines. On this GPU, \myla{} is 8.4--12.3\x{} faster than vLLM offloading. \myla{} is 3.2\x{} faster than KTransformers~\cite{10.1145/3731569.3764843} (four-model geomean using AVX2 \texttt{kt-kernel} v0.6.1 under SGLang), with tuned GPU-expert/prefill settings. On DeepSeek-V2-Lite, \myla{} is 12.4\x{} faster than tuned HybriMoE~\cite{zhong2025hybrimoe} using its released code, which consumes 9.7\x{} as much energy. Its prefetch and Python overheads, profiled separately on an RTX~3090 (Fig.~\ref{fig:lean-measurements}), contribute to this gap. We tune HybriMoE's cache size, prefetch depth, CPU threads, and CUDA-graph setting. Against tuned llama.cpp on end-to-end requests, \myla{} is 1.09--1.22\x{} faster for DeepSeek and ERNIE, whose weights exceed VRAM. In contrast, Qwen3 exceeds VRAM but benefits from fast PCIe~4.0 transfers, favoring llama.cpp's expert cache by 13\%; Qwen1.5-MoE largely fits in VRAM, leaving little benefit for CPU--GPU execution (llama.cpp can be 1--8\% faster when weights fit). These results delineate \myla{}'s benefits: fast transfers can favor caching, while near-complete GPU residency reduces the opportunity for CPU--GPU co-execution.

\textbf{Long-context and long-output inference.}
For extended workloads, \myla{} uses chunked prefill attention and refreshes GPU-resident experts using prompt routing. On 8K--32K-token contexts, it achieves geometric-mean speedups of 1.22\x{}, 1.44\x{}, and 1.47\x{} over ik\_llama.cpp, tuned llama.cpp, and default llama.cpp, respectively. For 2K/8K-token outputs, the corresponding gains are 1.26\x{}, 1.31\x{}, and 1.45\x{}.

\textbf{Acquisition and operating costs.}
We first consider GPU-card acquisition. The seven lean GPUs cost \$150--\$450, versus \$1,600 for the RTX~3090 (Fig.~\ref{fig:value-intro}). With \myla{} on both, lean GPUs deliver 2.06\x{} geometric-mean and up to 3.20\x{} generated tokens/s per GPU acquisition dollar across 21 cases. With llama.cpp on both, relative value is 1.63\x{}. Including used CPU acquisition prices~\cite{amcompute2026cpuprices,sharpest2026xeonv3prices} gives 2.04\x{} geometric-mean and up to 3.17\x{}. For operating electricity cost, we price measured CPU, DRAM, and GPU energy at \$0.1816/kWh~\cite{eia2026epm}. The cost per 1,000 requests is \(1000 E_{\mathrm{req}} \times 0.1816/(3.6\times10^6)\) USD, with \(E_{\mathrm{req}}\) in joules. Across the GPU--model pairs, this cost is 1.96\x{} higher on lean systems running \myla{} than on the RTX~3090 running \myla{} (geometric-mean ratio). Even so, the RTX~3090 recovers its higher card acquisition price only after at least 3.7 years of continuous inference (45 years at 2\,h/day), where break-even is possible at all.

\subsection{Mechanism Ablations}
\label{sec:eval-mechanisms}
We replace individual \myla{} mechanisms within the same engine, holding kernels, weights, and workloads fixed. The 11 tested GPU--model pairs draw from GTX~1080~Ti, RTX~2080~Ti, and Tesla~P100 running Qwen3, DeepSeek, Qwen1.5-MoE, and ERNIE. 

Fig.~\ref{fig:decomp}a answers three design questions within one engine. \emph{Where should experts execute?} CPU-only execution and whole-layer residency at equal VRAM slow requests by 1.85\x{} and 1.19\x{}. Global versus per-layer ranking changes latency by only about 1\%, highlighting expert \emph{granularity} over ranking. \emph{When should weights move?} Copy-on-miss slows requests by 1.72\x{} (up to 2.40\x{}) in Fig.~\ref{fig:decomp}a. In separate runs on the same 11 PCIe~3.0 GPU--model pairs, oracle one-layer-ahead prefetching using untimed routing traces remains 1.65\x{} slower. Thus, \myla{} streams nonresident weights during reuse-heavy prefill but keeps decode stationary. Its reuse-aware split prefills 1.24\x{} (long) and 1.55\x{} (short) faster than streaming every nonresident expert and 4.9\x{} and 2.2\x{} faster than CPU-only prefill (five offloaded pairs). This reuse awareness speeds prefill over llama.cpp most for short prompts (1.54\x{} vs.\ 1.26\x{} for long). This pattern is consistent with llama.cpp's default operator offload, which copies CPU-resident experts to the GPU for batched prefill. These copies are less easily amortized over short prompts.

\emph{How should execution be coordinated?} Per-expert CPU calls alone increase latency by 1.19\x{}. Adding copy-based handoffs raises the slowdown to 1.22\x{}, and to 1.46\x{} with whole-layer placement. Expert-granular placement uses GPU compute. Fused CPU execution and layer-granular coordination keep the remaining work inexpensive to overlap. This advantage holds across CPU and GPU resources. With 4, 8, and 16 pinned cores, \myla{} remains 1.27\x{}, 1.36\x{}, and 1.39\x{} faster (geomeans, Fig.~\ref{fig:decomp}b). Qwen3's lead grows with cores because its fused CPU experts scale better. For DeepSeek on the GTX~1080~Ti, \myla{} stays 1.23\x{} to 1.49\x{} faster from 3 to 10.9\,GB free (Fig.~\ref{fig:decomp}d). More resident experts let it exploit the GPU, while fused CPU experts sustain its lead when few fit.

\subsection{Analytical Model Validation}
\label{sec:eval-model}

% Keep the two remaining results together in a compact single-column float.

On the seven lean GPUs, calibration uses Qwen3 and DeepSeek-V2-Lite to predict held-out Qwen1.5-MoE, ERNIE, and OLMoE. On RTX~A4000, calibration uses DeepSeek and OLMoE to predict only Qwen1.5-MoE and ERNIE. We evaluate five VRAM budgets and two placement policies. Across 207 configurations, the mean prediction error is 4.8\%, with a 90th-percentile error of 8.5\% (Fig.~\ref{fig:decomp}c). Per held-out model and configuration, the predicted GPU ranking orders 96\% of GPU pairs correctly, misordered pairs differ by at most 8.8\% in measured throughput, and the predicted-fastest GPU is the measured fastest in 22 of 27 cases across both placement policies (at most 6.3\% slower otherwise). Expert-granular placement is never measurably slower than whole-layer placement (at most 1.2\%, when all experts fit).

\textbf{Choosing a GPU without target-model throughput measurements.} For each held-out model and VRAM budget, we use calibration routing statistics to predict the fastest GPU without timing target-model throughput. This choice is the measured fastest GPU in 13 of 15 decisions and achieves on average 99.3\% of the best throughput found by exhaustive measurement (at worst 93.7\%). Common rules of thumb do not: picking the newest GPU, the largest VRAM, or the highest memory bandwidth, or reusing the GPU ranking measured for another model (DeepSeek), is right in 7, 3, 0, and 5 decisions, losing 4.1\%, 13.3\%, 16.4\%, and 8.2\% of throughput on average and up to 17\%, 30\%, 29\%, and 25\%.

\section{Conclusions}
\myla{} shows that rethinking software around the constraints of lean hardware reclaims older GPUs as cost-effective MoE inference platforms. Across seven lean systems, it achieves a 1.35\x{} geometric-mean speedup over tuned llama.cpp and up to 3.2\x{} the tokens/s per acquisition dollar of an RTX~3090, while its lightweight analytical model predicts unseen-model decode throughput with 4.8\% mean error to guide deployment choices. Making emerging AI models accessible should depend not only on advancing hardware, but also on how effectively we use the compute already available.

\bibliographystyle{IEEEtran}
\bibliography{refs}

\end{document}